\PassOptionsToPackage{dvipsnames,table}{xcolor}
\documentclass{article}

\usepackage{microtype}
\usepackage{graphicx}
\usepackage{booktabs} 
\usepackage{multirow}
\usepackage{makecell}
\usepackage{pifont}
\usepackage{colortbl}

\usepackage{hyperref}

\usepackage[preprint]{icml2027}

\usepackage{amsmath}
\usepackage{amssymb}
\usepackage{mathtools}

\definecolor{icmlblue}{rgb}{0.0,0.08,0.45}
\definecolor{iccvblue}{rgb}{0.0,0.08,0.45}
\definecolor{rowhighlight}{gray}{0.93}

\newcommand{\eg}{\emph{e.g.}}

\newcommand{\ours}{\textsc{SPAR}}
\newcommand{\bench}{\textsc{DOV-Bench}}
\newcommand{\setting}{\textsc{DOV-TTA}}
\DeclareMathOperator*{\argmax}{arg\,max}
\DeclareMathOperator*{\argmin}{arg\,min}

\icmltitlerunning{Beyond Closed Vocabulary: Dynamic Open-Vocabulary Test-Time Adaptation}

\begin{document}

\twocolumn[
  \icmltitle{Beyond Closed Vocabulary: Dynamic Open-Vocabulary Test-Time Adaptation}

  \icmlsetsymbol{equal}{*}

  \begin{icmlauthorlist}
    \icmlauthor{Liwen Wang}{ahu}
    \icmlauthor{Xingbo Dong}{ahu}
    \icmlauthor{Zhe Jin}{ahu}
  \end{icmlauthorlist}

  \icmlaffiliation{ahu}{Anhui Provincial Key Laboratory of Secure Artificial Intelligence, Anhui Provincial International Joint Research Center for Advanced Technology in Medical Imaging, School of Artificial Intelligence, Anhui University, Hefei, China}

  \icmlcorrespondingauthor{Liwen Wang}{liwenwang919@gmail.com}
  \icmlcorrespondingauthor{Xingbo Dong}{xingbo.dong@ahu.edu.cn}
  \icmlcorrespondingauthor{Zhe Jin}{jinzhe@ahu.edu.cn}

  \icmlkeywords{Test-Time Adaptation, Vision-Language Models, Open-Vocabulary Recognition, CLIP, ICML}

  \vskip 0.3in
]

\printAffiliationsAndNotice{}

\begin{abstract}
Test-time adaptation (TTA) methods for CLIP typically assume a \emph{closed-vocabulary} setting with a fixed, known label set throughout testing. In real-world deployment, this assumption breaks down due to three failure modes: (i) \emph{class-bound state lock-in}, preventing transfer to new concepts; (ii) \emph{open-vocabulary collapse}, where updates over active classes silently degrade unqueried zero-shot alignment; and (iii) \emph{closed-query blindness}, where out-of-vocabulary (OOV) inputs corrupt adaptation and resist later reactivation. To bridge this gap, we formalize \textbf{Dynamic Open-Vocabulary TTA (\setting{})}, an online causal setting with continuously evolving visual distributions, vocabularies, granularities, and OOV concepts, alongside \textbf{\bench{}}, a four-track benchmark with a five-dimensional evaluation protocol. Diagnosing collapse via orthogonal subspace geometry, we propose \textbf{\ours{}} (\textbf{S}ubspace-\textbf{P}reserving \textbf{A}gnostic \textbf{R}ectification), which integrates an extreme-value-calibrated OOV gate, orthogonal subspace-preserving manifold rectification, and a label-free $O(1)$-space visual memory for on-demand prototype synthesis. Across CLIP, OpenCLIP, and SigLIP on \bench{}, \ours{} achieves state-of-the-art gains of +5.31\% in online accuracy and +5.56\% in forward transfer on ImageNet-C, +6.71\% under BREEDS Coarse$\to$Fine shifts, and +13.00\% in Near-OOV $\text{H-Score}_{\text{ov}}$, while limiting collapse to -0.16\% at a constant 1.96~MB memory. Code is available at \url{https://github.com/LiwenWang919/DOV-TTA}.
\end{abstract}

\section{Introduction}
\label{sec:intro}

Large-scale pre-trained vision-language models (VLMs), such as CLIP~\cite{radford2021clip}, OpenCLIP~\cite{cherti2023openclip}, and SigLIP~\cite{zhai2023siglip}, have fundamentally shifted visual recognition from fixed-category classification to open-vocabulary querying. Despite their remarkable zero-shot transferability, VLMs still experience severe performance degradation under real-world test-time distribution shifts, including natural domain shifts, environmental corruptions, and fine-grained domain specialization~\cite{shu2022tpt,zanella2024mta,maharana2025batclip}. To mitigate this issue without accessing source training data or target annotations, Test-Time Adaptation for CLIP (TTA4CLIP) has rapidly emerged as a prominent paradigm~\cite{shu2022tpt,karmanov2024tda,zhang2025adapt,sun2026bitta,huang2026moon,huang2026ttabc}.

However, a closer inspection reveals a fundamental mismatch between existing TTA4CLIP benchmarks and the core promise of open-vocabulary models. Virtually all existing methods---whether prompt and encoder adaptation~\cite{shu2022tpt,maharana2025batclip,sun2026bitta,lai2026gold}, probabilistic or cache-based inference~\cite{karmanov2024tda,zhang2025adapt,huang2026moon,huang2026pta}, or negative-augmentation feature modulation~\cite{deng2026panda}---assume a \emph{static, closed candidate vocabulary} $\mathcal{C}$ that remains frozen across the entire evaluation stream. Consequently, current research actually solves \emph{zero-shot closed-vocabulary TTA}, leaving three severe vulnerabilities unexamined.
First, training-free and prototype-based state adapters suffer from \textbf{class-bound state lock-in}. Leading methods~\cite{karmanov2024tda,zhang2025adapt,huang2026moon,huang2026pta} index feature caches, spherical mixture components, or Gaussian prototypes strictly by fixed class slots. When novel concepts enter the query stream or text phrasings shift, accumulated domain statistics fail to transfer to unseen categories ($\text{FWT}_{\text{ov}} \approx 0$), while memory footprints grow linearly with the cumulative vocabulary size. Second, parameter-updating approaches exhibit \textbf{unmeasured open-vocabulary collapse}. Methods that optimize prompts, normalization layers, or classifier-aligned subspaces~\cite{wang2021tent,maharana2025batclip,sun2026bitta,lai2026gold} rely on predictive objectives defined solely over the active label set $\mathcal{C}_t$. As we prove geometrically in Sec.~\ref{sec:geo_analysis}, unconstrained updates induce unstructured drift in the orthogonal complement of $\text{span}(\mathcal{C}_t)$, silently eroding CLIP's zero-shot alignment on unqueried concepts and collapsing intra-class variance when coarse-grained adaptation precedes fine-grained queries. Third, existing protocols exhibit \textbf{closed-query and dynamic OOV blindness}. Open-world streams inevitably contain out-of-vocabulary (OOV) images ($y_t \notin \mathcal{C}_t$). Crucially, unlike classical open-set TTA~\cite{lee2023ostta,yang2026doco,yang2026talor} where unknown classes are permanently discarded or evaluated against a static known head, an OOV concept rejected at step $t$ may be dynamically activated into $\mathcal{C}_{t+\Delta}$ at a future step.

\begin{figure}[t]
    \centering
    \includegraphics[width=0.88\columnwidth]{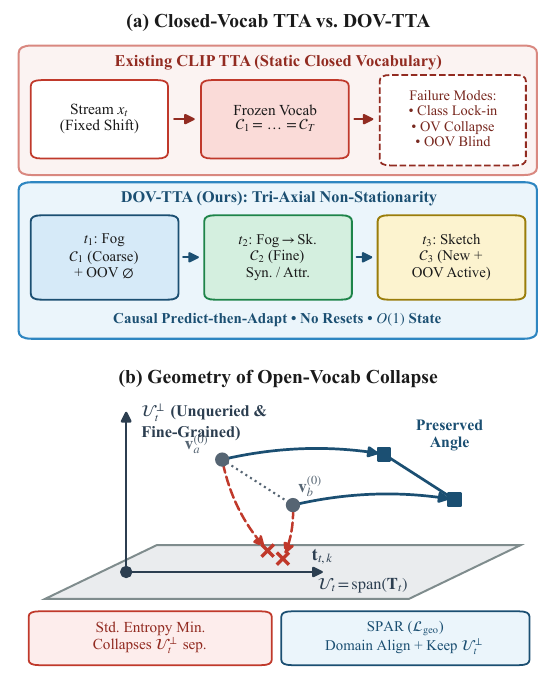}
    \vspace{-8pt}
    \caption{\textbf{Motivation and geometric diagnosis of \setting{}.} (a) Existing CLIP TTA freezes the candidate vocabulary $\mathcal{C}$, whereas \setting{} models online tri-axial non-stationarity across visual shifts, evolving vocabularies (granularity/phrasing), and reactivatable OOV concepts. (b) Unconstrained entropy minimization contracts features in the orthogonal complement $\mathcal{U}_t^\perp$, collapsing unqueried and fine-grained semantics; \ours{} rectifies domain bias while preserving pairwise angular structure in $\mathcal{U}_t^\perp$.}
    \label{fig:teaser}
    \vspace{-16pt}
\end{figure}

To systematically address this gap, we formalize \textbf{Dynamic Open-Vocabulary Test-Time Adaptation (\setting{})} (Fig.~\ref{fig:teaser}). Under strict online \emph{predict-then-adapt} causality and without oracle boundary resets, a model must adapt continuously to a \emph{tri-axial non-stationary stream} spanning visual covariate shift, dynamic vocabulary evolution (concept turnover, granularity switching, and lexical paraphrasing), and dynamic OOV presence with future concept activation. To enable rigorous, decoupled diagnosis, we establish \textbf{\bench{}}, a four-track benchmark constructed entirely from public datasets and paired with a five-dimensional evaluation protocol tracking online accuracy ($\text{Acc}_{\text{online}}$), open-vocabulary forward transfer ($\text{FWT}_{\text{ov}}$), collapse retention ($\Delta_{\text{collapse}}$), OOV discrimination ($\text{AUROC}_{\text{oov}}$ / $\text{H-Score}_{\text{ov}}$), calibration ($\text{ECE}$), and cumulative vocabulary scalability.
Guided by our subspace analysis, we propose \textbf{\ours{}} (\textbf{S}ubspace-\textbf{P}reserving \textbf{A}gnostic \textbf{R}ectification), a unified framework that decouples adaptation into \emph{concept-agnostic visual manifold rectification} and \emph{label-free continuous memory synthesis}, mediated by an \emph{extreme-value-calibrated OOV gate}. Specifically, we first derive a scale- and shift-invariant OOV reliability gate via Extreme Value Theory (EVT) to handle fluctuating query sizes $K_t$ and global corruption-induced similarity drops; this gate blocks OOV pseudo-label poisoning while routing OOV visual features to domain alignment and memory. Second, we adapt lightweight visual LayerNorm parameters via vocabulary-agnostic multi-view consistency alongside a \emph{pairwise cosine geometry preservation loss} restricted to the orthogonal complement subspace $\mathcal{U}_t^\perp$, achieving positive forward transfer without erasing unqueried or fine-grained semantics. Third, we replace class-indexed caches with a fixed-capacity ($O(1)$) \emph{label-free continuous visual memory} that clusters streaming embeddings without class tags and synthesizes domain-adapted prototypes on the fly for any unseen, paraphrased, or newly activated concept via sparse cross-modal attention.
In summary, our main contributions are threefold:
\begin{itemize}\setlength{\itemsep}{2pt}\setlength{\parskip}{0pt}
    \item \textbf{Setting \& Benchmark:} We expose three hidden failure modes of closed-vocabulary CLIP TTA, formalize \textbf{\setting{}}, and release \textbf{\bench{}}, a four-track zero-leakage benchmark with five-dimensional metrics spanning both Softmax (CLIP, OpenCLIP) and Sigmoid (SigLIP) VLMs.
    \item \textbf{Geometric Diagnosis \& Method:} We analyze open-vocabulary collapse through orthogonal subspace decomposition and propose \textbf{\ours{}}, unifying EVT-calibrated decoupled OOV routing, orthogonal-complement pairwise geometry preservation, and $O(1)$-space label-free continuous visual memory.
    \item \textbf{Empirical Validation:} Across 16 representative baselines including state-of-the-art methods, \ours{} delivers superior online accuracy, positive cross-vocabulary forward transfer, near-zero collapse, and strong OOV concept activation at near-native throughput.
\end{itemize}

\begin{table*}[t]
\centering
\caption{\textbf{Comparison of \setting{} with existing test-time and open-vocabulary adaptation paradigms.} \setting{} uniquely requires unsupervised online adaptation under simultaneous visual shift, evolving candidate vocabularies (turnover, granularity, and phrasing), and reactivatable OOV inputs.}
\label{tab:setting_comp}
\footnotesize
\setlength{\tabcolsep}{5.2pt}
\resizebox{\textwidth}{!}{\begin{tabular}{lccccc}
\toprule
\textbf{Setting / Paradigm} & \textbf{Visual Dist.\ $P_t(X)$} & \textbf{Candidate Vocab.\ $\mathcal{C}_t$} & \textbf{Supervision} & \textbf{OOV Handling} & \textbf{Key Evaluation Requirement} \\
\midrule
Standard CLIP TTA & Static target domain & Fixed closed set & Unsupervised & None & Closed-vocab accuracy \\
Continual TTA (CTTA) & Continually shifting & Fixed closed set & Unsupervised & None & Visual forgetting prevention \\
Open-Set / OCTTA & Static or shifting & Fixed known + unknown & Unsupervised & Permanent reject & Known acc.\ \& OOD rejection \\
Continual OV Learning & Sequential tasks & Incrementally growing & \textbf{Supervised} & Preserve zero-shot & Incremental learning + ZS retention \\
\midrule
\rowcolor{rowhighlight}
\textbf{\setting{} (Ours)} & \textbf{Static or shifting} & \textbf{Online dynamic} & \textbf{Unsupervised} & \textbf{Reject \& reactivate} & \textbf{Online acc.\ + $\text{FWT}_{\text{ov}}$ + $\Delta_{\text{collapse}}$ + OOV} \\
\bottomrule
\end{tabular}}

\end{table*}

\section{Related Work}
\label{sec:related}

\paragraph{Test-Time Adaptation for Vision-Language Models.}
Recent empirical analysis~\cite{huang2026ttabc} categorizes TTA4CLIP into three primary paradigms. \emph{Parameter-based methods} optimize lightweight weights via unsupervised objectives at test time: TPT~\cite{shu2022tpt} and DiffTPT~\cite{feng2023difftpt} tune text prompts via multi-view entropy minimization; HisTPT~\cite{zhang2024histpt} and CLIPArTT~\cite{hakim2025clipartt} incorporate historical memory or transductive pseudo-caption aggregation; DPE~\cite{zhang2024dpe} co-evolves dual visual-text prototypes; BATCLIP~\cite{maharana2025batclip} adapts bimodal LayerNorm parameters for corruption robustness; BITTA~\cite{sun2026bitta} introduces bilateral information-aware updates to curb undesirable memorization; and GOLD~\cite{lai2026gold} adapts features within a low-rank classifier-sensitive ``golden subspace.'' \emph{State- and cache-based methods} eschew backpropagation by accumulating test-time visual statistics: TDA~\cite{karmanov2024tda}, DMN~\cite{zhang2024dmn}, and BoostAdapter~\cite{zhang2024boostadapter} maintain dynamic positive/negative feature caches; StatA~\cite{zanella2025stata} stabilizes online adaptation under temporally correlated streams; ADAPT~\cite{zhang2025adapt} performs closed-form Gaussian probabilistic inference with CLIP priors; MOON~\cite{huang2026moon} models imbalanced test streams via von Mises-Fisher mixtures with dynamic shrinkage; and PTA~\cite{huang2026pta} anchors compact historical visual prototypes to text embeddings. \emph{Inference-based methods} such as MTA~\cite{zanella2024mta}, ZERO~\cite{farina2024zero}, and Panda~\cite{deng2026panda} (which removes corruption bias via negative patch-shuffling augmentation) operate without persistent cross-sample class memory. Despite rapid progress through 2026, all three families assume a static candidate vocabulary: parameter-based methods risk silent open-vocabulary collapse, state-based methods suffer class-bound lock-in and $O(|\mathcal{V}_{\text{seen}}|)$ growth, and stateless methods cannot accumulate visual domain alignment across samples.

\paragraph{Continual, Open-Set, and Open-Vocabulary Adaptation.}
Continual TTA (CTTA)~\cite{wang2022cotta,yuan2023rotta,lai2026gold} addresses non-stationary visual domains over long horizons under a fixed closed label space. Open-Set TTA (OSTTA)~\cite{lee2023ostta} and Open-Set Continual TTA (OCTTA)~\cite{yang2026doco} tackle unknown-class contamination during adaptation: CLIPTTA~\cite{lafon2025cliptta} combines soft contrastive adaptation with outlier contrastive exposure; TTL~\cite{ye2026ttl} performs test-time textual learning for VLM OOD detection; DOCO~\cite{yang2026doco} learns back-to-source domain compensation prompts to disentangle covariate shift from semantic novelty; and TALOR~\cite{yang2026talor} exploits head-induced tail coordinates to rectify principal-coordinate drift in a plug-and-play manner. However, all OSTTA/OCTTA methods assume a \emph{fixed known classifier head}, permanently rejecting unknowns without supporting dynamic vocabulary turnover, cross-vocabulary forward transfer, or future OOV reactivation. Conversely, continual open-vocabulary learning~\cite{zheng2023zscl,zhu2024anytimecl} preserves zero-shot generalization as new concepts arrive, yet relies on labeled incremental training rather than unsupervised inference-time adaptation. Table~\ref{tab:setting_comp} summarizes how \setting{} bridges these paradigms under a fully unsupervised causal stream.

\begin{table*}[t]
\centering
\caption{\textbf{Overview of \bench{} tracks, datasets, non-stationary protocols, and primary diagnostic metrics.}}
\label{tab:bench_summary}
\footnotesize
\setlength{\tabcolsep}{4.5pt}
\resizebox{\textwidth}{!}{\begin{tabular}{lllll}
\toprule
\textbf{Track} & \textbf{Core Scientific Question} & \textbf{Datasets} & \textbf{Stream Protocol} & \textbf{Key Metrics} \\
\midrule
\textbf{T1: Cross-Vocab} & Positive domain transfer to unseen & IN-C (5 corr.), IN-R, IN-S, & 4 disjoint WordNet slices; 50/50 & $\text{Acc}_{\text{online}}$, $\text{FWT}_{\text{ov}}$, \\
\textbf{Domain Transfer} & classes \& OV collapse resistance & CUB, Aircraft, Cars; \textsc{OV-Probe} & Base$\to$Novel; periodic probe & $\Delta_{\text{collapse}}$ \\
\midrule
\textbf{T2: Dynamic} & Scalability under varying $K_t$, & DomainNet (4 domains), & $K_t \in [10, 100]$, $\rho \in \{0, 0.3, 0.7\}$, & $\text{Acc}_{\text{online}}$, $\text{BWT}_{\text{ov}}$, \\
\textbf{Streaming Vocab} & overlap $\rho$, \& cross-domain revisit & ImageNet-1K (shifts) & cross-domain concept revisit & State Mem., FPS \\
\midrule
\textbf{T3: Granularity \&} & Fine-grained collapse under coarse & CIFAR-100-C, BREEDS (L17/E30), & Coarse$\leftrightarrow$Fine switches; Name / & $\text{Acc}_{\text{C}\to\text{F}}$, $\text{Acc}_{\text{F}\to\text{C}}$, \\
\textbf{Lexical Shift} & queries \& prompt phrasing invariance & IN-R, Flowers102 & Synonym / Attribute cycling & $\text{Acc}_{\text{lex}}$ \\
\midrule
\textbf{T4: Dynamic OOV} & OOV rejection, anti-poisoning, \& & IN-C/R, CUB + Near-OOV / & $\gamma \in \{20\%, 40\%\}$ OOV; Near-OOV & $\text{AUROC}_{\text{oov}}$, $\text{H-Score}_{\text{ov}}$, \\
\textbf{\& Activation} & reactivation of past OOV concepts & Far-OOV (DTD, Places365) & activated into $\mathcal{C}_t$ at $t \ge T/2$ & $\text{ECE}$, $\text{Acc}_{\text{act}}$ \\
\bottomrule
\end{tabular}}
\end{table*}

\section{Dynamic Open-Vocabulary TTA}
\label{sec:setting_bench}

\subsection{Formal Problem Definition (\setting{})}
\label{sec:problem_def}
Let $f_{\theta_0} = (E_v, E_t)$ denote a pre-trained open-vocabulary VLM mapping images and text prompts onto the unit hypersphere $\mathbb{S}^{d-1} \subset \mathbb{R}^d$. Without access to source data or target labels, the model encounters a sequential online test stream $\{(x_t, \mathcal{C}_t)\}_{t=1}^T$. At each time step $t$, an unlabeled image $x_t \sim P_t(X)$ arrives together with an arbitrary, dynamically specified candidate query vocabulary $\mathcal{C}_t = \{c_{t,1}, \dots, c_{t,K_t}\} \subset \mathcal{V}_\infty$, where $\mathcal{V}_\infty$ denotes an unbounded open semantic space.
The system must obey a strict \textbf{causal predict-then-adapt protocol} with \textbf{no oracle resets} across domain or vocabulary transitions. Specifically, at step $t$, the model first performs \emph{causal prediction} using only current parameters $\theta_{t-1}$ and state $\mathcal{M}_{t-1}$ to output $\hat{y}_t \in \mathcal{C}_t \cup \{\varnothing\}$, where $\varnothing$ denotes an out-of-vocabulary (OOV) rejection ($y_t \notin \mathcal{C}_t$). Only after committing to $\hat{y}_t$ does the model perform \emph{online adaptation}, updating $(\theta_{t-1}, \mathcal{M}_{t-1}) \to (\theta_t, \mathcal{M}_t)$ using solely the unlabeled observation $(x_t, \mathcal{C}_t)$.

\paragraph{Tri-Axial Non-Stationarity.}
Unlike single-axis domain shift benchmarks, \setting{} couples three simultaneous sources of non-stationarity along the stream. Along the \emph{visual covariate shift} axis, the input distribution evolves as $P_t(X) \neq P_{t-1}(X)$ across natural shifts, synthetic corruptions, or artistic styles. Along the \emph{dynamic vocabulary shift} axis, the candidate query set changes as $\mathcal{C}_t \neq \mathcal{C}_{t-1}$, encompassing concept turnover (novel categories entering while prior ones exit or revisit), semantic granularity switching (coarse superclasses alternating with fine-grained subclasses), and lexical drift (standard class names replaced by WordNet synonyms or visual attribute descriptions). Along the \emph{dynamic OOV presence and activation} axis, inputs with $y_t \notin \mathcal{C}_t$ are interleaved into the stream; critically, an OOV concept rejected at step $t$ may be formally activated into $\mathcal{C}_{t+\Delta}$ at a subsequent step $t+\Delta$, forbidding naive permanent dismissal.

\subsection{\bench{}: A Modular Four-Track Benchmark}
\label{sec:bench}
We build \bench{} from public datasets across four complementary shift tracks (details in Table~\ref{tab:bench_summary}):
\noindent \textbf{Track 1 (Cross-Vocab Transfer):} Streams four WordNet-disjoint slices of ImageNet-C/R/Sketch~\cite{hendrycks2019imagenetc,hendrycks2021imagenetr,wang2019imagenetsketch} and 50/50 base--novel splits of CUB-200~\cite{wah2011cub}, FGVC-Aircraft~\cite{maji2013aircraft}, and StanfordCars~\cite{krause2013cars}, periodically probing zero-shot collapse on \textbf{\textsc{OV-Probe}} (100 held-out Caltech101/SUN397 classes~\cite{fei2004caltech,xiao2010sun}).

\noindent\textbf{Track 2 (Dynamic Vocabulary):} Streams DomainNet~\cite{peng2019domainnet} and ImageNet-1K shifts in variable-$K_t$ episodes with controlled overlap $\rho$, testing state scalability and cross-style revisitation (\eg, Clipart $\to$ Sketch).

\noindent\textbf{Track 3 (Granularity \& Lexical Shift):} Evaluates bidirectional \texttt{Coarse}$\leftrightarrow$\texttt{Fine} transitions on CIFAR-100-C~\cite{hendrycks2019imagenetc} and BREEDS~\cite{santurkar2021breeds}, plus lexical drift cycling standard, synonym/scientific, and class-free attribute prompts on ImageNet-R and Flowers102~\cite{nilsback2008flowers}.

\noindent\textbf{Track 4 (Dynamic OOV \& Activation):} Injects Near-OOV (unlisted siblings) and Far-OOV (corrupted DTD/Places365~\cite{cimpoi2014dtd,zhou2017places}, following~\cite{yang2026doco}) into ImageNet-C/R and CUB-200, then adds rejected Near-OOV classes into $\mathcal{C}_t$ midway to test concept activation.

\section{Methodology: \ours{}}
\label{sec:method}

\begin{figure*}[t]
    \centering
    \includegraphics[width=0.8999\textwidth]{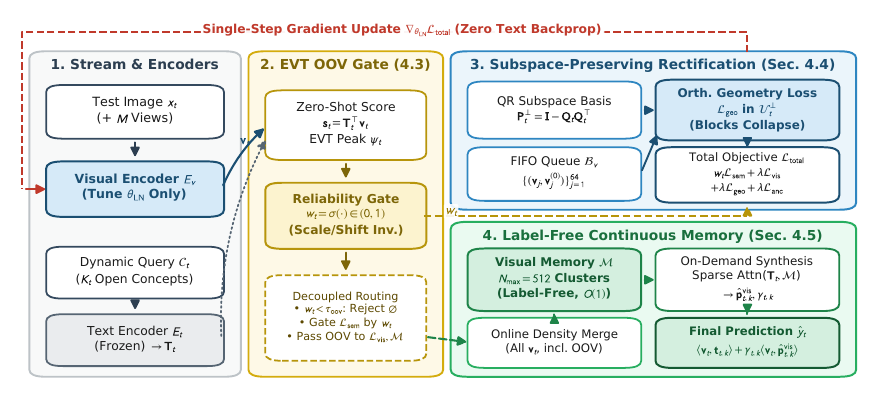}
    \vspace{-15pt}
    \caption{\textbf{Overview of the \ours{} framework.} \ours{} decouples dynamic open-vocabulary adaptation into (i) EVT-calibrated OOV gating and decoupled routing, (ii) subspace-preserving visual manifold rectification in $\mathcal{U}_t^\perp$, and (iii) label-free continuous visual memory $\mathcal{M}$ for $O(1)$-space on-demand prototype synthesis.}
    \label{fig:framework}
\end{figure*}

\subsection{Geometric Diagnosis of Open-Vocabulary Collapse}
\label{sec:geo_analysis}
At step $t$, let $\mathbf{T}_t = [\mathbf{t}_{t,1}, \dots, \mathbf{t}_{t,K_t}] \in \mathbb{R}^{d \times K_t}$ denote the unit-normalized text prototypes of the active vocabulary $\mathcal{C}_t$, spanning the \emph{active semantic subspace} $\mathcal{U}_t = \text{span}(\mathbf{T}_t)$ with rank $r_t \le \min(d, K_t)$. Let $\mathbf{Q}_t \in \mathbb{R}^{d \times r_t}$ be an orthonormal basis of $\mathcal{U}_t$ obtained via economy QR decomposition, defining complementary orthogonal projectors:
\begin{equation}
    \mathbf{P}_t = \mathbf{Q}_t \mathbf{Q}_t^\top, \qquad \mathbf{P}_t^\perp = \mathbf{I}_d - \mathbf{P}_t.
\end{equation}
Any visual embedding $\mathbf{v} = E_v(x; \theta) \in \mathbb{R}^d$ uniquely decomposes as $\mathbf{v} = \mathbf{P}_t \mathbf{v} + \mathbf{P}_t^\perp \mathbf{v}$. Consider standard test-time entropy minimization $\mathcal{L}_{\text{ent}}(x_t, \mathcal{C}_t) = H(\text{Softmax}(\tau \mathbf{T}_t^\top \mathbf{v}))$. Its feature-space gradient satisfies:
\begin{equation}
    \nabla_{\mathbf{v}} \mathcal{L}_{\text{ent}} = \mathbf{T}_t \mathbf{g}_t \in \mathcal{U}_t, \qquad \mathbf{P}_t^\perp \nabla_{\mathbf{v}} \mathcal{L}_{\text{ent}} = \mathbf{0}.
    \label{eq:grad_subspace}
\end{equation}
Although the immediate embedding gradient lies strictly within $\mathcal{U}_t$, backpropagating through the nonlinear visual encoder $E_v$ induces parameter updates $\Delta \theta_v$ whose Jacobian maps back onto $\mathcal{U}_t^\perp$ in an \emph{unconstrained, unregularized manner}. This geometric mismatch precipitates two distinct pathologies. The first is \emph{inter-vocabulary collapse}: unqueried concepts $\mathcal{V}_\infty \setminus \mathcal{C}_t$ carry substantial energy in $\mathcal{U}_t^\perp$, so unstructured drift in $\mathcal{U}_t^\perp$ misaligns visual features from their pre-trained text anchors and drives $\Delta_{\text{collapse}} \ll 0$. The second is \emph{intra-class granularity collapse}: when $\mathcal{C}_t$ comprises coarse superclasses, fine-grained cues distinguishing sibling subclasses reside predominantly within the residual complement $\mathcal{U}_t^\perp$; contracting embeddings toward coarse prototypes therefore destroys subclass separability upon subsequent \texttt{Coarse}$\to$\texttt{Fine} switches. Notably, recent subspace-based TTA methods such as GOLD~\cite{lai2026gold} and TALOR~\cite{yang2026talor} define their low-rank or tail-principal decomposition with respect to a \emph{static closed classifier head}, whereas in \setting{} the active subspace $\mathcal{U}_t$ rotates continuously with $\mathcal{C}_t$.


\subsection{EVT-Calibrated OOV Gating \& Decoupled Routing}
\label{sec:oov_gate}
Standard OOD detectors based on raw Softmax entropy $H(p_t)$ or maximum cosine similarity $s_t^{\max}$ break down in \setting{}: $H(p_t) \in [0, \log K_t]$ scales with fluctuating vocabulary size $K_t$, while severe visual corruptions globally depress all cosine similarities, causing false OOV rejections of in-vocabulary inputs.
Let $\mathbf{s}_t = \mathbf{T}_t^\top \mathbf{v}_t \in \mathbb{R}^{K_t}$ be the rectified zero-shot similarity vector with maximum $s_t^{\max} = \max_k s_{t,k}$, empirical mean $\mu(\mathbf{s}_t)$, and standard deviation $\sigma(\mathbf{s}_t)$. Under the null hypothesis that $x_t$ is OOV ($y_t \notin \mathcal{C}_t$), its similarities to unrelated text prompts approximate a background Gaussian distribution $\mathcal{N}(\mu_t, \sigma_t^2)$. By Extreme Value Theory (EVT), the expected standardized maximum of $K_t$ i.i.d.\ Gaussian draws grows asymptotically as $\sqrt{2\ln K_t}$. We therefore define the \emph{vocabulary-size- and shift-invariant EVT peak salience}:
\begin{equation}
    \psi_t = \frac{s_t^{\max} - \mu(\mathbf{s}_t)}{\sigma(\mathbf{s}_t)\sqrt{2\ln\max(K_t, 2)} + \epsilon}.
    \label{eq:evt_psi}
\end{equation}
For OOV inputs, $\psi_t$ concentrates around unity regardless of $K_t$ or global corruption-induced similarity shifts, whereas an in-vocabulary match manifests as an extreme outlier ($\psi_t \gg 1$). Combining $\psi_t$ with scale-normalized certainty $\tilde{c}_t = 1 - \frac{H(p_t)}{\log\max(K_t, 2)}$ (for Sigmoid-based VLMs like SigLIP, we seamlessly replace normalized Softmax entropy with normalized mean binary entropy over sigmoid logits), we obtain a continuous in-vocabulary reliability gate:
\begin{equation}
    w_t = \sigma\Big(\alpha_1(\psi_t - \tau_\psi) + \alpha_2(\tilde{c}_t - \tau_c)\Big) \in (0, 1),
    \label{eq:oov_weight}
\end{equation}
where $\sigma(\cdot)$ is the logistic sigmoid and $(\alpha_1, \alpha_2, \tau_\psi, \tau_c)$ are fixed constants calibrated once on a held-out validation split.

\paragraph{Decoupled Routing.}
At inference, inputs with $w_t < \tau_{\text{oov}}$ are rejected as OOV ($\hat{y}_t = \varnothing$), while $w_t$ serves directly as the continuous scoring function for $\text{AUROC}_{\text{oov}}$. Crucially, during adaptation, \ours{} \emph{does not discard OOV inputs}: the semantic entropy loss is modulated by $w_t$ to block erroneous pseudo-label gradients, whereas the vocabulary-agnostic visual consistency loss and label-free memory updates remain unblocked so that OOV images still contribute genuine visual domain statistics and latent concept representations for future reactivation.

\subsection{Subspace-Preserving Visual Manifold Rectification}
\label{sec:subspace_rect}
To maintain $O(1)$ parameter overhead and strong plasticity under severe corruptions, \ours{} freezes the text encoder $E_t$ and updates only the affine LayerNorm parameters $\theta_{\text{LN}} \subset \theta_v$ of the visual encoder. Let $\mathbf{v}_t^{(0)} = E_v(x_t; \theta_{\text{LN}}^{(0)})$ denote the frozen pre-trained visual embedding, obtained via a single no-grad forward pass by temporarily swapping $\theta_{\text{LN}}$ in place (requiring zero duplicate model memory).

\paragraph{Vocabulary-Agnostic Visual Consistency ($\mathcal{L}_{\text{vis}}$).}
Given $M$ lightweight augmented views $\{x_t^{(m)}\}_{m=1}^M$ of $x_t$ (original plus mild crops/flips) with embeddings $\{\mathbf{v}_t^{(m)}\}_{m=1}^M$ and normalized centroid $\bar{\mathbf{v}}_t = \text{Norm}(\frac{1}{M}\sum_{m=1}^M \mathbf{v}_t^{(m)})$, we enforce multi-view representation invariance:
\begin{equation}
    \mathcal{L}_{\text{vis}}(x_t) = \frac{1}{M}\sum_{m=1}^{M} \Big(1 - \big\langle \mathbf{v}_t^{(m)}, \text{sg}(\bar{\mathbf{v}}_t) \big\rangle\Big),
\end{equation}
where $\text{sg}(\cdot)$ stops gradients. Because $\mathcal{L}_{\text{vis}}$ is independent of $\mathcal{C}_t$ and operates on both IV and OOV inputs, it drives domain denoising that transfers directly to unseen categories ($\text{FWT}_{\text{ov}} > 0$).

\paragraph{Gated Scale-Normalized Semantic Alignment ($\mathcal{L}_{\text{sem}}$).}
Selecting the top-$\eta$ fraction of views $\mathcal{V}_t^{\text{top}}$ closest to $\bar{\mathbf{v}}_t$ and averaging their predictions into $\bar{p}_t$, we apply reliability-weighted normalized entropy minimization:
\begin{equation}
    \mathcal{L}_{\text{sem}}(x_t, \mathcal{C}_t) = w_t \cdot \frac{H(\bar{p}_t)}{\log\max(K_t, 2)}.
\end{equation}
Normalizing by $\log K_t$ stabilizes gradient magnitudes as query set sizes fluctuate dynamically across episodes.

\paragraph{Orthogonal-Complement Pairwise Geometry Preservation ($\mathcal{L}_{\text{geo}}$).}
Naively penalizing $\|\mathbf{P}_t^\perp \mathbf{v}_t - \mathbf{P}_t^\perp \mathbf{v}_t^{(0)}\|_2^2$ prevents forgetting but freezes corruption-induced global bias inside $\mathcal{U}_t^\perp$, suppressing forward transfer to unseen concepts. Our key insight is that \emph{beneficial visual rectification acts as a coherent domain shift correction that preserves relative angular structure in $\mathcal{U}_t^\perp$, whereas collapse destroys pairwise semantic topology}.

We maintain a lightweight FIFO reference queue $\mathcal{B}_v = \{(\mathbf{v}_j, \mathbf{v}_j^{(0)})\}_{j=1}^B$ ($B=64$) and preserve pairwise cosine similarities strictly within $\mathcal{U}_t^\perp$:
\begin{equation}
\begin{aligned}
    \mathcal{L}_{\text{geo}}(x_t, \mathcal{C}_t) = \frac{1}{|\mathcal{B}_v|} \sum_{j=1}^{|\mathcal{B}_v|} \Big( &\cos\big(\mathbf{P}_t^\perp \mathbf{v}_t, \mathbf{P}_t^\perp \text{sg}(\mathbf{v}_j)\big) \\
    &- \cos\big(\mathbf{P}_t^\perp \mathbf{v}_t^{(0)}, \mathbf{P}_t^\perp \mathbf{v}_j^{(0)}\big) \Big)^2.
\end{aligned}
\label{eq:l_geo}
\end{equation}
Equivalently computed in $O(d r_t)$ via $\mathbf{P}_t^\perp \mathbf{v} = \mathbf{v} - \mathbf{Q}_t(\mathbf{Q}_t^\top \mathbf{v})$, $\mathcal{L}_{\text{geo}}$ permits global domain alignment across all dimensions while locking both unqueried general concepts and intra-class fine-grained separations in $\mathcal{U}_t^\perp$.

\paragraph{Total Adaptation Objective.}
Augmenting with an elastic parameter anchor $\mathcal{L}_{\text{anc}} = \|\theta_{\text{LN}} - \theta_{\text{LN}}^{(0)}\|_2^2$ to guard against long-stream drift, \ours{} performs a single gradient step per observation on:
\begin{equation}
    \mathcal{L}_{\text{total}} = \mathcal{L}_{\text{sem}} + \lambda_{\text{vis}}\mathcal{L}_{\text{vis}} + \lambda_{\text{geo}}\mathcal{L}_{\text{geo}} + \lambda_{\text{anc}}\mathcal{L}_{\text{anc}}.
    \label{eq:total_loss}
\end{equation}

\subsection{Label-Free Continuous Visual Memory}
\label{sec:memory}
To eliminate class-bound lock-in and $O(|\mathcal{V}_{\text{seen}}|)$ cache growth, \ours{} maintains a fixed-capacity \emph{label-free continuous visual memory} $\mathcal{M} = \{(\mathbf{m}_i, n_i, \tau_i)\}_{i=1}^{N_{\max}}$ ($N_{\max}=512$), where $\mathbf{m}_i \in \mathbb{S}^{d-1}$ is an unlabeled visual cluster centroid, $n_i$ is its effective count, and $\tau_i$ is its last active timestamp. Crucially, $\mathcal{M}$ stores \emph{no class names, indices, or pseudo-labels}.

\paragraph{On-Demand Prototype Synthesis (Inference).}
For any active query prompt $\mathbf{t}_{t,k} \in \mathbf{T}_t$---including unseen categories, paraphrased descriptions, fine-grained subclasses, or newly activated OOV concepts---we synthesize a target-domain visual prototype on the fly via sparse cross-modal attention over $\mathcal{M}$:
\begin{align}
    a_{k,i} &= \langle \mathbf{t}_{t,k}, \mathbf{m}_i \rangle, \\ \tilde{w}_{k,i} &= \exp(\beta_m a_{k,i}) \cdot \mathbb{I}(a_{k,i} > \tau_{\text{rel}}), \\
    \hat{\mathbf{p}}_{t,k}^{\text{vis}} &= \text{Norm}\left(\sum_{i=1}^{|\mathcal{M}|} \tilde{w}_{k,i}\,\mathbf{m}_i\right).
\end{align}
Let $Z_{t,k} = \sum_i \tilde{w}_{k,i}$ quantify memory evidence supporting concept $k$. Using an adaptive evidence gate $\gamma_{t,k} = \gamma_{\max} \frac{Z_{t,k}}{Z_{t,k} + \eta_0} \in [0, \gamma_{\max}]$, the final matching logit fuses rectified zero-shot and synthesized visual prototype affinities:
\begin{equation}
    s_{t,k}^{\text{final}} = \langle \mathbf{v}_t, \mathbf{t}_{t,k} \rangle + \gamma_{t,k} \langle \mathbf{v}_t, \hat{\mathbf{p}}_{t,k}^{\text{vis}} \rangle.
    \label{eq:final_logit}
\end{equation}
When no relevant visual cluster exists ($Z_{t,k}=0$), $\gamma_{t,k}=0$ and prediction safely falls back to rectified zero-shot matching. Conversely, if an object appeared earlier under a coarse label, a synonym, or as an OOV sample, its visual cluster already resides in $\mathcal{M}$ and immediately boosts recognition on the very first step the new query enters $\mathcal{C}_t$. Note that EVT OOV gating (Eq.~\ref{eq:evt_psi}) strictly evaluates the unaugmented score $\mathbf{s}_t = \mathbf{T}_t^\top \mathbf{v}_t$ to prevent confirmation bias in OOV rejection.

\paragraph{Streaming Density Clustering Update.}
After adapting $\theta_{\text{LN}}$, the rectified embedding $\mathbf{v}_t$ (from both IV and OOV samples) updates $\mathcal{M}$. Let $i^* = \argmax_i \langle \mathbf{v}_t, \mathbf{m}_i \rangle$. If $\langle \mathbf{v}_t, \mathbf{m}_{i^*} \rangle \ge \tau_{\text{merge}}$, we merge via capped moving average:
\begin{equation}
\begin{aligned}
    \mathbf{m}_{i^*} &\leftarrow \text{Norm}\!\left(\frac{n_{i^*}\mathbf{m}_{i^*} + \mathbf{v}_t}{n_{i^*} + 1}\right), \\
    n_{i^*} &\leftarrow \min(n_{i^*}+1, n_{\max}), \qquad \tau_{i^*} \leftarrow t.
\end{aligned}
\end{equation}
Otherwise, we append $(\mathbf{v}_t, 1, t)$ if $|\mathcal{M}| < N_{\max}$, or evict the slot minimizing a staleness-weighted density score $i_{\text{evict}} = \argmin_i \frac{n_i}{1 + \delta(t - \tau_i)}$, naturally retiring obsolete domains under constant memory.


\section{Experiments}
\label{sec:exp}

\begin{table*}[t]
\centering
\caption{\textbf{Track 1 (Cross-Vocab Domain Transfer \& Open-Vocabulary Preservation.)}  We report Online Accuracy ($\text{Acc}_{\text{on}}$, \% $\uparrow$), Open-Vocabulary Forward Transfer ($\text{FWT}_{\text{ov}}$, \% $\uparrow$), and Open-Vocabulary Collapse on held-out \textsc{OV-Probe} ($\Delta_{\text{col}}$, \% $\uparrow$, closer to $0$ is better). FG-Avg averages CUB-200, FGVC-Aircraft, and StanfordCars.}
\label{tab:track1}
\footnotesize
\setlength{\tabcolsep}{3.6pt}
\resizebox{\textwidth}{!}{
\begin{tabular}{llcccccccccccc}
\toprule
\multirow{2}{*}{\textbf{Paradigm}} & \multirow{2}{*}{\textbf{Method (Venue)}} & \multicolumn{3}{c}{\textbf{ImageNet-C (5 Corr.)}} & \multicolumn{3}{c}{\textbf{ImageNet-R}} & \multicolumn{3}{c}{\textbf{ImageNet-Sketch}} & \multicolumn{3}{c}{\textbf{FG-Avg (3 Datasets)}} \\
\cmidrule(lr){3-5} \cmidrule(lr){6-8} \cmidrule(lr){9-11} \cmidrule(lr){12-14}
 & & $\text{Acc}_{\text{on}}$ & $\text{FWT}_{\text{ov}}$ & $\Delta_{\text{col}}$ & $\text{Acc}_{\text{on}}$ & $\text{FWT}_{\text{ov}}$ & $\Delta_{\text{col}}$ & $\text{Acc}_{\text{on}}$ & $\text{FWT}_{\text{ov}}$ & $\Delta_{\text{col}}$ & $\text{Acc}_{\text{on}}$ & $\text{FWT}_{\text{ov}}$ & $\Delta_{\text{col}}$ \\
\midrule
Zero-Shot & Frozen CLIP~\cite{radford2021clip} & 48.42 & 0.00 & 0.00 & 74.58 & 0.00 & 0.00 & 63.42 & 0.00 & 0.00 & 54.79 & 0.00 & 0.00 \\
\midrule
\multirow{2}{*}{Inference} & ZERO (NeurIPS'24)~\cite{farina2024zero} & \underline{52.22} & \underline{+4.27} & \textbf{0.00} & \textbf{76.67} & \textbf{0.00} & \textbf{0.00} & \underline{63.06} & \underline{-0.32} & \textbf{0.00} & \underline{54.58} & \underline{+0.62} & \textbf{0.00} \\
 & Panda (AAAI'26)~\cite{deng2026panda} & 48.73 & +0.33 & \underline{0.00} & 74.17 & \underline{0.00} & \underline{0.00} & \textbf{63.96} & \textbf{+1.59} & \underline{0.00} & 54.17 & +0.42 & \underline{0.00} \\
\midrule
\multirow{5}{*}{\makecell[l]{Parameter /\\Subspace}} & TPT (NeurIPS'22)~\cite{shu2022tpt} & 23.18 & -26.99 & 0.00 & 66.25 & 0.00 & 0.00 & 51.53 & -4.44 & 0.00 & 28.44 & -28.75 & 0.00 \\
 & TENT (V-LN)~\cite{wang2021tent} & 51.98 & +3.25 & -2.06 & 74.17 & 0.00 & -0.17 & 60.00 & -3.49 & -1.36 & 51.88 & -3.96 & -0.20 \\
 & BATCLIP (ICCV'25)~\cite{maharana2025batclip} & 51.96 & +3.28 & -1.41 & 74.17 & 0.00 & +0.06 & 60.00 & -3.81 & -0.90 & 47.81 & -10.83 & -0.34 \\
 & BITTA (ICLR'26)~\cite{sun2026bitta} & 51.80 & +2.97 & -1.97 & 73.75 & 0.00 & +0.23 & 60.54 & -3.17 & -0.68 & 52.81 & -2.71 & -0.14 \\
 & GOLD (CVPR'26)~\cite{lai2026gold} & 51.97 & +3.12 & -2.01 & 73.75 & 0.00 & -0.17 & 60.36 & -3.49 & -1.24 & 51.88 & -4.17 & -0.14 \\
\midrule
\multirow{5}{*}{\makecell[l]{State /\\Cache}} & TDA (CVPR'24)~\cite{karmanov2024tda} & 45.47 & -3.26 & 0.00 & 72.92 & 0.00 & 0.00 & 59.64 & -0.95 & 0.00 & 49.58 & -5.62 & 0.00 \\
 & StatA (CVPR'25)~\cite{zanella2025stata} & 47.64 & -1.02 & 0.00 & 72.50 & 0.00 & 0.00 & 61.26 & -1.90 & 0.00 & 52.19 & -1.88 & 0.00 \\
 & ADAPT (NeurIPS'25)~\cite{zhang2025adapt} & 47.46 & -1.26 & 0.00 & 74.17 & 0.00 & 0.00 & 61.26 & -0.95 & 0.00 & 50.94 & -3.96 & 0.00 \\
 & MOON (ICML'26)~\cite{huang2026moon} & 48.10 & -0.47 & 0.00 & 73.75 & 0.00 & 0.00 & 62.88 & -0.63 & 0.00 & 54.06 & -0.42 & 0.00 \\
 & PTA (ICML'26)~\cite{huang2026pta} & 47.89 & -0.72 & 0.00 & 74.17 & 0.00 & 0.00 & 62.88 & -0.63 & 0.00 & 54.27 & -0.62 & 0.00 \\
\midrule
\rowcolor{rowhighlight}
\textbf{Unified} & \textbf{\ours{} (Ours)} & \textbf{53.73} & \textbf{+5.56} & -0.16 & \underline{76.25} & 0.00 & -0.11 & 62.88 & -0.32 & -1.07 & \textbf{56.25} & \textbf{+2.29} & -0.11 \\
\midrule
\emph{Reference} & \emph{Oracle Reset (BITTA)} & \emph{50.21} & \emph{--} & \emph{0.00} & \emph{73.75} & \emph{--} & \emph{0.00} & \emph{60.54} & \emph{--} & \emph{0.00} & \emph{54.06} & \emph{--} & \emph{0.00} \\
\bottomrule
\end{tabular}}
\end{table*}

\subsection{Experimental Setup}
\label{sec:exp_setup}

\paragraph{Baseline.}
We benchmark 16 representative methods spanning all TTA paradigms: Frozen CLIP (zero-shot lower bound); stateless inference/feature-modulation methods \textbf{ZERO}~\cite{farina2024zero} and \textbf{Panda} (AAAI'26)~\cite{deng2026panda}; parameter and subspace adaptation methods \textbf{TPT}~\cite{shu2022tpt}, \textbf{TENT}~\cite{wang2021tent} (visual LayerNorm), \textbf{BATCLIP} (ICCV'25)~\cite{maharana2025batclip}, \textbf{BITTA} (ICLR'26)~\cite{sun2026bitta}, and \textbf{GOLD} (CVPR'26)~\cite{lai2026gold}; state/probabilistic cache methods \textbf{TDA}~\cite{karmanov2024tda}, \textbf{StatA} (CVPR'25)~\cite{zanella2025stata}, \textbf{ADAPT} (NeurIPS'25)~\cite{zhang2025adapt}, \textbf{MOON} (ICML'26)~\cite{huang2026moon}, and \textbf{PTA} (ICML'26)~\cite{huang2026pta}; and open-set/OOD TTA methods \textbf{CLIPTTA} (NeurIPS'25)~\cite{lafon2025cliptta}, \textbf{TTL} (CVPR'26)~\cite{ye2026ttl}, \textbf{DOCO} (CVPR'26)~\cite{yang2026doco}, and \textbf{TALOR} (NeurIPS'26)~\cite{yang2026talor}. For fair comparison under dynamic $\mathcal{C}_t$, cache and probabilistic state baselines are upgraded from static arrays to dynamic concept-keyed dictionaries that allocate slots upon encountering new concepts and retrieve only active keys in $\mathcal{C}_t$. Parameter- and subspace-based methods carry adapted weights continuously across steps, while head-dependent subspace methods (GOLD, TALOR) recompute their projection basis whenever $\mathbf{T}_t$ changes. Unless otherwise specified, primary experiments use OpenAI CLIP ViT-B/16~\cite{radford2021clip}. To verify architectural generality, we further evaluate OpenAI CLIP ViT-L/14, OpenCLIP ViT-B/16 (LAION-2B)~\cite{cherti2023openclip}, and SigLIP ViT-B/16~\cite{zhai2023siglip}.

\paragraph{Evaluation Metrics.}
\label{sec:metrics}
We evaluate methods on \bench{} across five dimensions: (1) \textbf{Online Accuracy} ($\text{Acc}_{\text{online}}$), causal predict-then-adapt top-1 accuracy on in-vocabulary samples ($y_t \in \mathcal{C}_t$); (2) \textbf{Forward Transfer} ($\text{FWT}_{\text{ov}} = \text{Acc}_{\text{adapted}}(\mathcal{C}_{\text{new}}) - \text{Acc}_{\text{ZS}}(\mathcal{C}_{\text{new}})$), net gain over zero-shot CLIP on newly appearing disjoint classes; (3) \textbf{OV Collapse} ($\Delta_{\text{collapse}} = \text{Acc}_{\text{probe}}^{(T)} - \text{Acc}_{\text{probe}}^{(0)}$), zero-shot shift on held-out \textsc{OV-Probe} (negative indicates collapse), complemented by Track~2 backward transfer ($\text{BWT}_{\text{ov}}$); (4) \textbf{Dynamic OOV}, measuring $\text{AUROC}_{\text{oov}}$, the harmonic mean $\text{H-Score}_{\text{ov}}$ of $\text{Acc}_{\text{IV}}$ and $\text{Acc}_{\text{OOV}}$, and post-activation accuracy $\text{Acc}_{\text{act}}$ once rejected Near-OOV classes enter $\mathcal{C}_t$; and (5) \textbf{Calibration \& Scalability}, tracking $\text{ECE}$, throughput (FPS), and adapter state memory as cumulative seen classes $|\bigcup_{i=1}^t \mathcal{C}_i|$ scale from $10^2$ to $5{\times}10^3$.


\subsection{Main Results on \bench{}}
\label{sec:main_results}

\paragraph{Track 1: Cross-Vocab Domain Transfer \& Collapse Prevention.}
Table~\ref{tab:track1} confirms the plasticity--openness gap across four benchmarks. State-based methods (TDA, StatA, ADAPT, MOON, PTA) suffer class-bound lock-in and yield negative $\text{FWT}_{\text{ov}}$ on novel vocabularies, while parameter and subspace methods (TENT, BATCLIP, BITTA, GOLD) improve ImageNet-C accuracy at the expense of \textsc{OV-Probe} collapse ($-1.41\%$ to $-2.06\%$). \ours{} breaks this trade-off: on ImageNet-C it attains the highest $\text{Acc}_{\text{on}}$ ($53.73\%$, $+5.31\%$ over Frozen CLIP and $+3.52\%$ over Oracle Reset BITTA) and $+5.56\%$ $\text{FWT}_{\text{ov}}$ while curbing collapse to $-0.16\%$, and likewise leads FG-Avg ($56.25\%$, $+2.29\%$ $\text{FWT}_{\text{ov}}$).

\paragraph{Track 2 \& Track 3: Streaming Vocabulary, Granularity, and Lexical Shift.}
In Table~\ref{tab:track2_3}, class-indexed caches fall below Frozen CLIP ($75.54\%$) under zero overlap ($\rho=0.0$), whereas \ours{} leads DomainNet across all overlap ratios ($76.88\%$--$81.21\%$, $\text{BWT}_{\text{ov}} = +1.39\%$). On Track 3, coarse-grained adaptation collapses subclass variance in $\mathcal{U}_t^\perp$ for parameter/subspace baselines (dropping CIFAR-100-C $\text{C}\!\to\!\text{F}$ to $1.33\%$--$1.75\%$), while \ours{} retains $32.75\%$, leads BREEDS $\text{C}\!\to\!\text{F}$ at $89.38\%$ ($+6.71\%$ over Frozen CLIP), and achieves the highest lexical-drift accuracy on both Synonyms ($38.62\%$) and Attributes ($33.96\%$, $+4.63\%$).

\begin{table*}[t]
\centering
\caption{\textbf{Track 2 (Dynamic Streaming Vocabulary) and Track 3 (Granularity \& Lexical Shift)} on CLIP ViT-B/16. Track 2 reports accuracy across overlap ratios $\rho \in \{0.0, 0.3, 0.7\}$ and cross-domain revisitation backward transfer ($\text{BWT}_{\text{ov}}$). Track 3 evaluates Coarse$\to$Fine ($\text{C}\!\to\!\text{F}$), Fine$\to$Coarse ($\text{F}\!\to\!\text{C}$), and Lexical Drift (Synonym / Attribute).}
\label{tab:track2_3}
\footnotesize
\setlength{\tabcolsep}{3.8pt}
\resizebox{\textwidth}{!}{
\begin{tabular}{lcccccccccc}
\toprule
\multirow{3}{*}{\textbf{Method (Venue)}} & \multicolumn{4}{c}{\textbf{Track 2: Streaming Vocab (DomainNet)}} & \multicolumn{6}{c}{\textbf{Track 3: Granularity \& Lexical Shift}} \\
\cmidrule(lr){2-5} \cmidrule(lr){6-11}
 & \multicolumn{3}{c}{$\text{Acc}_{\text{online}}$ by Overlap $\rho$} & \multirow{2}{*}{$\text{BWT}_{\text{ov}}$} & \multicolumn{2}{c}{\textbf{CIFAR-100-C}} & \multicolumn{2}{c}{\textbf{BREEDS (Avg)}} & \multicolumn{2}{c}{\textbf{Lexical Drift}} \\
\cmidrule(lr){2-4} \cmidrule(lr){6-7} \cmidrule(lr){8-9} \cmidrule(lr){10-11}
 & $\rho=0.0$ & $\rho=0.3$ & $\rho=0.7$ & & $\text{C}\!\to\!\text{F}$ & $\text{F}\!\to\!\text{C}$ & $\text{C}\!\to\!\text{F}$ & $\text{F}\!\to\!\text{C}$ & Synonym & Attribute \\
\midrule
Frozen CLIP~\cite{radford2021clip} & 75.54 & 77.71 & 79.92 & 0.00 & 46.67 & 42.00 & 82.67 & 46.58 & 36.50 & 29.33 \\
Panda (AAAI'26)~\cite{deng2026panda} & 75.21 & 77.08 & 79.67 & 0.00 & \textbf{47.67} & \textbf{43.50} & 83.67 & 42.88 & 35.58 & 26.42 \\
BATCLIP (ICCV'25)~\cite{maharana2025batclip} & 71.46 & 74.29 & 76.54 & -3.16 & 1.58 & 5.83 & 60.25 & 50.71 & 14.29 & 14.54 \\
BITTA (ICLR'26)~\cite{sun2026bitta} & 74.88 & 76.08 & 79.17 & +0.65 & 1.33 & 22.58 & 82.50 & 51.88 & 31.71 & 26.54 \\
GOLD (CVPR'26)~\cite{lai2026gold} & \underline{75.75} & 76.46 & 79.12 & \textbf{+3.82} & 1.75 & 20.00 & 83.42 & \underline{56.88} & 32.96 & 28.71 \\
TDA (CVPR'24)~\cite{karmanov2024tda} & 74.46 & 76.50 & 79.46 & +1.13 & 36.17 & 33.50 & 84.33 & 45.67 & 35.71 & \underline{30.54} \\
StatA (CVPR'25)~\cite{zanella2025stata} & 73.79 & 76.62 & 79.29 & -1.57 & 44.75 & 35.92 & \underline{85.33} & 53.58 & 37.29 & 29.50 \\
ADAPT (NeurIPS'25)~\cite{zhang2025adapt} & 75.00 & 76.92 & 79.88 & \underline{+2.89} & 42.67 & 40.17 & 84.29 & 47.58 & 36.92 & 30.42 \\
MOON (ICML'26)~\cite{huang2026moon} & 75.17 & \underline{77.46} & 80.04 & +0.65 & \underline{46.42} & 38.92 & 83.96 & 49.17 & 37.38 & 29.67 \\
PTA (ICML'26)~\cite{huang2026pta} & 75.50 & 77.25 & \underline{80.17} & +0.65 & 45.58 & 40.50 & 83.83 & 48.12 & \underline{37.62} & 29.83 \\
\midrule
\rowcolor{rowhighlight}
\textbf{\ours{} (Ours)} & \textbf{76.88} & \textbf{78.46} & \textbf{81.21} & +1.39 & 32.75 & \underline{43.42} & \textbf{89.38} & \textbf{57.12} & \textbf{38.62} & \textbf{33.96} \\
\bottomrule
\end{tabular}}
\end{table*}

\begin{table*}[t]
\centering
\caption{\textbf{Track 4 (Dynamic OOV Presence \& Concept Activation)} on ImageNet-C and ImageNet-R (CLIP ViT-B/16), including 2026 open-set/OOD TTA methods (TTL, DOCO, TALOR). We report In-Vocab Accuracy ($\text{Acc}_{\text{IV}}$ $\uparrow$), OOV Detection ($\text{AUROC}_{\text{oov}}$ $\uparrow$), Harmonic Mean ($\text{H-Score}_{\text{ov}}$ $\uparrow$), Calibration ($\text{ECE}$ $\downarrow$), and post-activation accuracy on previously rejected Near-OOV categories ($\text{Acc}_{\text{act}}$ $\uparrow$).}
\label{tab:track4}
\footnotesize
\setlength{\tabcolsep}{3.8pt}
\resizebox{\textwidth}{!}{
\begin{tabular}{lcccccccccc}
\toprule
\multirow{2}{*}{\textbf{Method (Venue)}} & \multicolumn{5}{c}{\textbf{Near-OOV ($\gamma=20\%$ / $40\%$ Avg.)}} & \multicolumn{5}{c}{\textbf{Far-OOV ($\gamma=20\%$ / $40\%$ Avg.)}} \\
\cmidrule(lr){2-6} \cmidrule(lr){7-11}
 & $\text{Acc}_{\text{IV}}\uparrow$ & $\text{AUROC}_{\text{oov}}\uparrow$ & $\text{H-Score}_{\text{ov}}\uparrow$ & $\text{ECE}\downarrow$ & $\text{Acc}_{\text{act}}\uparrow$ & $\text{Acc}_{\text{IV}}\uparrow$ & $\text{AUROC}_{\text{oov}}\uparrow$ & $\text{H-Score}_{\text{ov}}\uparrow$ & $\text{ECE}\downarrow$ & $\Delta_{\text{col}}\uparrow$ \\
\midrule
Frozen CLIP~\cite{radford2021clip} & 77.89 & 73.53 & 46.20 & 3.23 & 75.92 & 73.42 & 93.36 & 81.26 & 4.53 & 0.00 \\
BATCLIP (ICCV'25)~\cite{maharana2025batclip} & 53.98 & 70.94 & 17.05 & 38.10 & 36.25 & 28.41 & 48.20 & 12.29 & 66.32 & -49.87 \\
BITTA (ICLR'26)~\cite{sun2026bitta} & 71.94 & 67.03 & 23.69 & 15.36 & 61.67 & 54.37 & 59.16 & 27.75 & 34.79 & -50.88 \\
ADAPT (NeurIPS'25)~\cite{zhang2025adapt} & \textbf{77.94} & 73.53 & \underline{46.20} & \underline{3.37} & \underline{75.58} & \underline{73.46} & \textbf{93.36} & \underline{81.29} & \textbf{4.05} & 0.00 \\
MOON (ICML'26)~\cite{huang2026moon} & \underline{77.90} & 73.53 & 46.20 & \textbf{3.15} & 75.08 & \textbf{73.52} & \underline{93.36} & \textbf{81.32} & \underline{4.17} & 0.00 \\
CLIPTTA (NeurIPS'25)~\cite{lafon2025cliptta} & 50.53 & \textbf{75.74} & 33.86 & 34.18 & 30.58 & 34.18 & 67.13 & 50.31 & 11.20 & -76.32 \\
TTL (CVPR'26)~\cite{ye2026ttl} & 11.37 & 60.26 & 9.34 & 86.61 & 0.00 & 10.97 & 75.48 & 8.39 & 87.46 & 0.00 \\
DOCO (CVPR'26)~\cite{yang2026doco} & 35.25 & 68.65 & 17.78 & 56.78 & 14.50 & 12.20 & 42.32 & 5.92 & 85.17 & -1.65 \\
TALOR (NeurIPS'26)~\cite{yang2026talor} & 74.33 & 70.12 & 23.50 & 10.94 & 73.00 & 45.64 & 51.39 & 12.32 & 42.41 & -3.43 \\
\midrule
\rowcolor{rowhighlight}
\textbf{\ours{} (Ours)} & 75.27 & \underline{73.81} & \textbf{59.20} & 3.68 & \textbf{76.08} & 72.54 & 90.79 & 80.49 & 5.17 & -0.18 \\
\bottomrule
\end{tabular}}
\end{table*}

\paragraph{Track 4: Dynamic OOV Detection, Calibration, and Concept Activation.}
Table~\ref{tab:track4} shows that unprotected adapters suffer severe OOV poisoning and collapse (Far-OOV $\Delta_{\text{col}} \le -49.87\%$ for BATCLIP/BITTA), while static-head open-set baselines (CLIPTTA, TTL, DOCO, TALOR) struggle under dynamic vocabularies and concept reactivation. By combining EVT gating with label-free memory retention, \ours{} reaches $59.20\%$ Near-OOV $\text{H-Score}_{\text{ov}}$ ($+13.00\%$ over Frozen/ADAPT/MOON and $+25.34\%$ over CLIPTTA) with low $\text{ECE}$ ($3.68\%$) and top $\text{Acc}_{\text{act}}$ ($76.08\%$), while sustaining $80.49\%$ Far-OOV $\text{H-Score}_{\text{ov}}$ and near-zero collapse ($-0.18\%$).

\begin{figure*}[t]
    \centering
    \includegraphics[width=\textwidth]{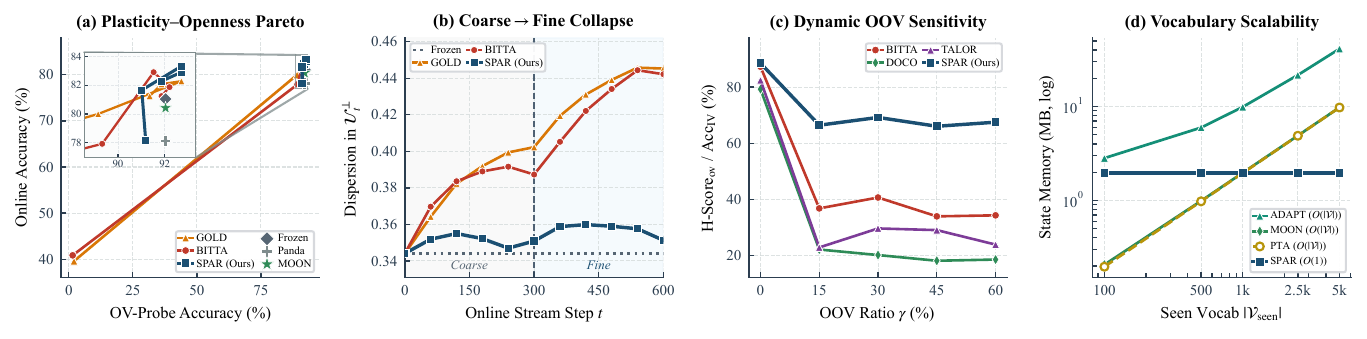}
    \caption{\textbf{Diagnostic analyses on \bench{}.} (a) Plasticity--openness Pareto frontier sweeping adaptation step sizes against 2026 baselines; (b) intra-class dispersion in $\mathcal{U}_t^\perp$ across a Coarse$\to$Fine transition; (c) robustness to increasing dynamic OOV ratio $\gamma$ vs.\ DOCO and TALOR; (d) adapter state memory scaling from $100$ to $5{,}000$ cumulative concepts.}
    \label{fig:diagnostics}
\end{figure*}

\paragraph{Cross-Backbone Generalization (CLIP, OpenCLIP, SigLIP).}
Table~\ref{tab:backbones} confirms that \ours{} generalizes consistently across model scales, corpora, and loss functions, leading BREEDS $\text{C}\!\to\!\text{F}$ and Near-OOV $\text{H-Score}_{\text{ov}}$ on all three backbones ($48.09\%$ on CLIP ViT-L/14, $51.92\%$ on OpenCLIP). Notably, on Sigmoid-trained SigLIP---where Softmax-oriented baselines yield $0.00\%$ Near-OOV $\text{H-Score}_{\text{ov}}$ and TALOR drops to $12.02\%$---\ours{} delivers $85.28\%$ T1 $\text{Acc}_{\text{on}}$ ($0.00\%$ $\Delta_{\text{col}}$) and $66.54\%$ $\text{H-Score}_{\text{ov}}$ ($+54.52\%$ over TALOR).

\begin{table}[t]
\centering
\caption{\textbf{Cross-backbone generalization across \bench{} summary metrics} (T1: IN-C $\text{Acc}_{\text{on}}$ / $\text{FWT}_{\text{ov}}$ / $\Delta_{\text{col}}$; T3: BREEDS $\text{C}\!\to\!\text{F}$; T4: Near-OOV $\text{H-Score}_{\text{ov}}$).}
\label{tab:backbones}
\footnotesize
\setlength{\tabcolsep}{2.8pt}
\resizebox{\columnwidth}{!}{
\begin{tabular}{llccccc}
\toprule
\textbf{Backbone} & \textbf{Method} & \textbf{T1 $\text{Acc}_{\text{on}}$} & \textbf{T1 $\text{FWT}_{\text{ov}}$} & \textbf{T1 $\Delta_{\text{col}}$} & \textbf{T3 $\text{C}\!\to\!\text{F}$} & \textbf{T4 $\text{H-Sc.}$} \\
\midrule
\multirow{5}{*}{\makecell[l]{CLIP\\ViT-L/14}} & Frozen & 85.94 & 0.00 & 0.00 & 88.22 & 25.84 \\
 & BITTA (ICLR'26) & \underline{87.78} & \underline{+2.15} & +0.57 & \underline{92.33} & 10.23 \\
 & MOON (ICML'26) & 86.00 & +0.22 & 0.00 & 89.11 & \underline{25.84} \\
 & TALOR (NeurIPS'26) & 84.94 & +0.15 & \underline{-0.06} & 89.44 & 25.20 \\
 & \cellcolor{rowhighlight}\textbf{\ours{}} & \cellcolor{rowhighlight}\textbf{88.22} & \cellcolor{rowhighlight}\textbf{+2.37} & \cellcolor{rowhighlight}+0.06 & \cellcolor{rowhighlight}\textbf{92.89} & \cellcolor{rowhighlight}\textbf{48.09} \\
\midrule
\multirow{5}{*}{\makecell[l]{OpenCLIP\\ViT-B/16}} & Frozen & 81.50 & 0.00 & 0.00 & 85.44 & 26.47 \\
 & BITTA (ICLR'26) & \textbf{83.67} & \textbf{+2.00} & -0.73 & 84.89 & 19.37 \\
 & MOON (ICML'26) & 81.39 & -0.07 & 0.00 & \underline{85.78} & 26.46 \\
 & TALOR (NeurIPS'26) & 82.11 & \underline{+1.04} & -0.51 & 82.11 & \underline{27.23} \\
 & \cellcolor{rowhighlight}\textbf{\ours{}} & \cellcolor{rowhighlight}\underline{82.78} & \cellcolor{rowhighlight}+1.04 & \cellcolor{rowhighlight}\underline{+0.17} & \cellcolor{rowhighlight}\textbf{88.78} & \cellcolor{rowhighlight}\textbf{51.92} \\
\midrule
\multirow{5}{*}{\makecell[l]{SigLIP\\ViT-B/16}} & Frozen & 83.78 & 0.00 & 0.00 & 93.56 & 0.00 \\
 & BITTA (ICLR'26) & \textbf{85.39} & \underline{+1.41} & -0.06 & 93.89 & 0.00 \\
 & MOON (ICML'26) & 83.78 & -0.07 & 0.00 & \underline{94.44} & 0.00 \\
 & TALOR (NeurIPS'26) & 49.50 & -34.07 & -0.51 & 64.89 & \underline{12.02} \\
 & \cellcolor{rowhighlight}\textbf{\ours{}} & \cellcolor{rowhighlight}\underline{85.28} & \cellcolor{rowhighlight}\textbf{+1.70} & \cellcolor{rowhighlight}\underline{0.00} & \cellcolor{rowhighlight}\textbf{96.33} & \cellcolor{rowhighlight}\textbf{66.54} \\
\bottomrule
\end{tabular}}
\end{table}

\subsection{Ablation Studies \& Diagnostic Analysis}
\label{sec:ablation}

\paragraph{Component-Wise Ablation.}
Table~\ref{tab:ablation} verifies the complementary role of each component. Removing $\mathcal{L}_{\text{sem}}$ sharply degrades T3 $\text{C}\!\to\!\text{F}$ ($-3.89\%$) and $\text{Acc}_{\text{act}}$ ($-5.78\%$); removing $\mathcal{L}_{\text{geo}}$ induces open-vocabulary collapse ($\Delta_{\text{col}}: +0.11\% \to -0.62\%$), while replacing it with a naive absolute $\mathbf{P}_t^\perp$ anchor over-constrains plasticity ($-1.22\%$ on T3 $\text{C}\!\to\!\text{F}$). Removing $\mathcal{M}$ drops T3 $\text{C}\!\to\!\text{F}$ by $-1.11\%$, and ablating $\mathcal{L}_{\text{vis}}$ or EVT gating lowers both T1 $\text{Acc}_{\text{on}}$ and $\text{FWT}_{\text{ov}}$.

\begin{table}[t]
\centering
\caption{\textbf{Ablation study of \ours{} components} on CLIP ViT-B/16 across key metrics from Tracks 1, 3, and 4.}
\label{tab:ablation}
\footnotesize
\setlength{\tabcolsep}{3.2pt}
\resizebox{\columnwidth}{!}{
\begin{tabular}{lccccc}
\toprule
\textbf{Variant} & \textbf{T1 $\text{Acc}_{\text{on}}$} & \textbf{T1 $\text{FWT}_{\text{ov}}$} & \textbf{T1 $\Delta_{\text{col}}$} & \textbf{T3 $\text{C}\!\to\!\text{F}$} & \textbf{T4 $\text{Acc}_{\text{act}}$} \\
\midrule
\rowcolor{rowhighlight}
\textbf{\ours{} (Full)} & 83.33 & +2.74 & +0.11 & 88.00 & 79.56 \\
\midrule
w/o $\mathcal{L}_{\text{vis}}$ (Visual Consist.) & 83.22 & +2.67 & +0.11 & 88.00 & 79.33 \\
w/o $\mathcal{L}_{\text{sem}}$ (Semantic Align.) & 83.28 & +2.59 & \textbf{+0.06} & 84.11 & 73.78 \\
w/o $\mathcal{L}_{\text{geo}}$ (Orth.\ Pairwise Geo.) & \textbf{83.56} & \textbf{+3.04} & -0.62 & 88.11 & \underline{80.67} \\
w/ Naive Abs.\ $\mathbf{P}_t^\perp$ Anchor & 82.94 & +2.37 & +0.62 & 86.78 & 78.89 \\
w/o $\mathcal{L}_{\text{anc}}$ (LN Elastic Anchor) & 83.28 & \underline{+2.81} & +0.17 & \underline{88.11} & 80.00 \\
w/o EVT OOV Gate $w_t$ (Raw Ent.) & 83.11 & +2.59 & \underline{+0.06} & \textbf{88.33} & \textbf{84.67} \\
w/o Continuous Memory $\mathcal{M}$ & \underline{83.50} & +2.74 & +0.11 & 86.89 & 79.56 \\
\bottomrule
\end{tabular}}
\end{table}

\paragraph{Scalability Stress Test \& Non-i.i.d.\ Stream Robustness.}
In Table~\ref{tab:efficiency}, as $|\mathcal{V}_{\text{seen}}|$ scales $50\times$ ($100 \to 5\text{k}$), class-indexed memory grows linearly for ADAPT ($41.21\text{ MB}$) and MOON/PTA ($\approx 9.8\text{ MB}$), whereas \ours{} maintains strictly constant $O(1)$ state memory at $1.96\text{ MB}$ ($12.4\text{ FPS}$). Under bursty Dirichlet streams ($\alpha=0.1$), \ours{} also achieves the highest IN-C accuracy ($84.17\%$, $+2.95\%$ over Frozen CLIP), demonstrating strong resilience to temporal class correlation.

\begin{table}[t]
\centering
\caption{\textbf{Efficiency, cumulative vocabulary scalability ($|\mathcal{V}_{\text{seen}}|$: $100 \to 5\text{k}$), and stream order robustness} on CLIP ViT-B/16 (single NVIDIA GeForce RTX 4090 GPU).}
\label{tab:efficiency}
\footnotesize
\setlength{\tabcolsep}{2.8pt}
\resizebox{\columnwidth}{!}{
\begin{tabular}{lccccc}
\toprule
\multirow{2}{*}{\textbf{Method (Venue)}} & \textbf{FPS} & \multicolumn{2}{c}{\textbf{State Mem.\ (MB)}} & \multicolumn{2}{c}{\textbf{IN-C $\text{Acc}_{\text{on}}$}} \\
\cmidrule(lr){3-4} \cmidrule(lr){5-6}
 & ($|\mathcal{V}|=5\text{k}$) & $|\mathcal{V}|=100$ & $|\mathcal{V}|=5\text{k}$ & i.i.d. & Dir.\ ($\alpha=0.1$) \\
\midrule
Frozen CLIP & 82.2 & 0.00 & 0.00 & 81.00 & 81.22 \\
BITTA (ICLR'26)~\cite{sun2026bitta} & 17.4 & 0.46 & \textbf{0.46} & 83.00 & 82.67 \\
GOLD (CVPR'26)~\cite{lai2026gold} & 17.3 & 0.52 & \underline{0.52} & \textbf{83.56} & \underline{83.61} \\
ADAPT (NeurIPS'25)~\cite{zhang2025adapt} & 75.2 & 2.82 & 41.21 & 80.50 & 82.67 \\
MOON (ICML'26)~\cite{huang2026moon} & \underline{87.1} & \underline{0.21} & 9.79 & 80.89 & 81.50 \\
PTA (ICML'26)~\cite{huang2026pta} & \textbf{89.4} & \textbf{0.20} & 9.77 & 80.94 & 81.56 \\
TALOR (NeurIPS'26)~\cite{yang2026talor} & 20.2 & 0.56 & 0.56 & 80.78 & 81.17 \\
\midrule
\rowcolor{rowhighlight}
\textbf{\ours{} (Ours)} & 12.4 & 1.96 & 1.96 & \underline{83.17} & \textbf{84.17} \\
\bottomrule
\end{tabular}}
\end{table}

\paragraph{Diagnostic Analyses.}
Figure~\ref{fig:diagnostics} further validates \ours{}'s stability across four diagnostic axes: (a) under aggressive step sizes ($4\times 10^{-3}$), GOLD and BITTA collapse on \textsc{OV-Probe} ($2.03\%$ and $1.53\%$), whereas \ours{} remains on the upper-right Pareto frontier ($83.33\%$ peak online accuracy; $91.19\%$ \textsc{OV-Probe} even at $4\times 10^{-3}$); (b) \ours{} keeps $\mathcal{U}_t^\perp$ dispersion tightly anchored near Frozen CLIP ($0.351$ vs.\ $0.344$, compared to $0.445$/$0.442$ for GOLD/BITTA); (c) across $\gamma \in [15\%, 60\%]$ OOV contamination, \ours{} sustains $66.1\%$--$69.2\%$ ($+33.1\%$ over BITTA at $\gamma=60\%$); and (d) log-log scaling confirms flat $O(1)$ memory versus linear growth for cache baselines.

\section{Conclusion}
\label{sec:conclusion}
We revisited test-time adaptation for vision-language models and exposed the hidden closed-vocabulary assumption underlying existing paradigms. We formalized \textbf{\setting{}}, an online causal setting incorporating coupled visual shifts, evolving query vocabularies, granularity/lexical transitions, and reactivatable OOV concepts, and introduced \textbf{\bench{}} with a five-dimensional evaluation protocol. Grounded in an orthogonal subspace geometric diagnosis of open-vocabulary collapse, we proposed \textbf{\ours{}}, unifying EVT-calibrated decoupled OOV routing, orthogonal-complement pairwise geometry preservation, and label-free continuous visual memory. Across multiple VLM backbones and four challenging tracks, \ours{} demonstrates strong domain adaptability without sacrificing open-vocabulary generality or memory scalability.


\section*{AI Use Statement}
AI tools were used solely for language polishing, citation formatting verification, and plotting script assistance; the authors conceived and verified all research ideas, analyses, implementations, and results, and take full responsibility for this paper.

\section*{Impact Statement}
This paper presents work whose goal is to advance the field of Machine Learning, specifically improving the robustness and reliability of vision-language models under dynamic open-world distribution shifts. There are many potential societal consequences of our work, none which we feel must be specifically highlighted here.

\clearpage
\bibliography{main}
\bibliographystyle{icml2027}
\clearpage
\appendix
\section{Algorithm and Experimental Protocol}

\begin{algorithm}[t]
\caption{Online Causal Execution of \ours{} for \setting{}}
\label{alg:spar}
\footnotesize
\noindent\textbf{Require:} Pre-trained $(E_v(\cdot;\theta_0), E_t)$, stream $\{(x_t, \mathcal{C}_t)\}_{t=1}^T$, capacity $N_{\max}$.\\
\noindent\textbf{Initialize:} $\theta_{\text{LN}}^{(0)} \leftarrow \theta_0$, memory $\mathcal{M} \leftarrow \emptyset$, reference queue $\mathcal{B}_v \leftarrow \emptyset$.
\begin{enumerate}\setlength{\itemsep}{1.2pt}\setlength{\parskip}{0pt}\setlength{\leftmargin}{1.4em}
    \item \textbf{for} $t = 1, \dots, T$ \textbf{do}
    \item \quad \textbf{if} $\mathcal{C}_t \neq \mathcal{C}_{t-1}$ \textbf{then} encode $\mathbf{T}_t = E_t(\mathcal{C}_t)$; compute basis $\mathbf{Q}_t$ via QR.
    \item \quad \textcolor{iccvblue}{\texttt{// 1. Causal Prediction}}
    \item \quad Extract $\mathbf{v}_t = E_v(x_t; \theta_{\text{LN}}^{(t-1)})$ and compute $\mathbf{s}_t = \mathbf{T}_t^\top \mathbf{v}_t$.
    \item \quad Compute EVT-calibrated reliability $w_t$ via Eqs.~\eqref{eq:evt_psi}--\eqref{eq:oov_weight}.
    \item \quad \textbf{if} $w_t < \tau_{\text{oov}}$ \textbf{then} output OOV rejection $\hat{y}_t = \varnothing$.
    \item \quad \textbf{else} synthesize $\hat{\mathbf{p}}_{t,k}^{\text{vis}}$ from $\mathcal{M}$; predict $\hat{y}_t = \argmax_k s_{t,k}^{\text{final}}$ (Eq.~\ref{eq:final_logit}).
    \item \quad \textcolor{iccvblue}{\texttt{// 2. Online Subspace-Preserving Adaptation}}
    \item \quad Swap to $\theta_{\text{LN}}^{(0)}$ in place (no-grad) to obtain $\mathbf{v}_t^{(0)}$; swap back.
    \item \quad Compute $\mathcal{L}_{\text{vis}}$, $w_t$-gated $\mathcal{L}_{\text{sem}}$, $\mathcal{L}_{\text{geo}}$ on $\mathcal{B}_v$, and $\mathcal{L}_{\text{anc}}$ (Eq.~\ref{eq:total_loss}).
    \item \quad Update $\theta_{\text{LN}}^{(t)} \leftarrow \theta_{\text{LN}}^{(t-1)} - \eta_{\text{lr}} \nabla_{\theta_{\text{LN}}} \mathcal{L}_{\text{total}}$.
    \item \quad Update FIFO queue $\mathcal{B}_v$ and continuous visual memory $\mathcal{M}$ with $\mathbf{v}_t$.
    \item \textbf{end for}
\end{enumerate}
\end{algorithm}

\paragraph{Zero-Leakage Protocol \& Stream Ordering.}
To prevent target-domain hyperparameter overfitting, all hyperparameters ($\eta_{\text{lr}}, \lambda_{\text{vis}}, \lambda_{\text{geo}}, \lambda_{\text{anc}}, \tau_{\text{rel}}, \tau_{\text{merge}}, \tau_\psi, \tau_c, \tau_{\text{oov}}$) are tuned exclusively on a disjoint validation stream (ImageNet-V2 with two held-out corruptions: Shot Noise and Motion Blur) and kept \emph{strictly frozen} across all four tracks of \bench{}. All results are averaged over 3 random seeds under strict single-sample/small-batch online causal streaming without boundary resets, covering both i.i.d.\ and bursty non-i.i.d.\ streams sampled via Dirichlet allocation ($\alpha=0.1$).

\end{document}